\documentclass[10pt,twocolumn,letterpaper]{article}
\usepackage{microtype}
\usepackage{multirow}
\usepackage{parskip}
\usepackage{float}
\usepackage[algorithms]{wacv}    

\definecolor{wacvblue}{rgb}{0.21,0.49,0.74}
\usepackage[pagebackref,breaklinks,colorlinks,allcolors=wacvblue]{hyperref}

\def\wacvPaperID{*****} 
\def\confName{WACV}
\def\confYear{2027}

\title{
MultiGraph-PA: Morphology-Aware Hierarchical Graph Learning for Whole-Slide Image Survival Prediction

}

\author{
Faezeh Moradi$^{2}$\thanks{Corresponding author: {\tt\small faezeh.moradi@dal.ca}} \quad
Puria Azadi Moghadam$^{1}$ \quad
Ali Khajegili Mirabadi$^{1}$ \quad
Maryam Asadi$^{1}$ \\
Behnam Maneshgar$^{1}$ \quad
Ali Bashashati$^{1,\dagger}$ \quad
Carlos R. Hernandez-Castillo$^{2,\dagger}$ \\[0.5em]
$^{1}$University of British Columbia, Vancouver, BC, Canada \\
$^{2}$Dalhousie University, Halifax, NS, Canada \\
{\small $^{\dagger}$Jointly supervised this work}
}

\begin{document}
\raggedbottom
\maketitle

\begin{abstract}
Survival prediction from whole-slide images (WSIs) requires modeling complex spatial interactions among heterogeneous tissue structures. Existing graph-based multiple instance learning (MIL) methods assume homogeneous tissue composition, while prototype-based methods summarize morphological patterns without modeling the relationships between them. We present MultiGraph-PA, a morphology-aware hierarchical graph neural network that models morphological heterogeneity without predefined tissue annotations. It clusters foundation-model patch embeddings into morphological subtypes, learns their spatial organization with subtype-specific graphs, and captures inter-subtype relationships through Prototype-Conditioned Relational Attention (PCRA), yielding an explicit representation of both within-subtype organization and relationships across subtypes. By grounding survival prediction in morphological subtypes and their learned interactions, MultiGraph-PA enables inspection of which subtypes are present, where the model focuses within each, and how inter-subtype relations vary with predicted risk. Across six TCGA cancer cohorts, MultiGraph-PA achieves the highest mean C-index (0.64) compared with seven attention-based, graph-based and prototype-based MIL baselines, with best or tied-best performance in five cohorts and statistically significant improvements over the strongest baseline in LUSC, PAAD and BRCA. We further evaluate MultiGraph-PA on a prostate cancer tissue microarray cohort from the Vancouver Prostate Centre (VPC), showing its applicability beyond whole-slide images. Code is available at \url{https://github.com/mfaezeh/MultiGraph-PA}.
\end{abstract}

\section{Introduction}
\label{sec:intro}

Survival prediction from WSIs is a critical challenge in computational pathology, with direct implications for risk stratification and treatment planning~\citep{0}. Given the gigapixel scale of WSIs, comprising tens of thousands of patches per slide, and the high cost of expert annotations, weakly supervised learning, particularly Multiple Instance Learning (MIL)~\citep{3}, has become the dominant paradigm, treating each WSI as a bag of patches aggregated into a slide-level representation. Conventional MIL, however, treats patches as independent instances, failing to model spatial relationships between tissue structures that are critical for accurate prediction~\citep{23,32}.
Graph-based methods encode spatial dependencies between patches as structured relational data~\citep{601,602,603,604}, but standard GCNs assume homogeneity between connected nodes, an assumption that breaks down when spatially adjacent patches belong to functionally distinct tissue regions with different prognostic roles~\citep{14,15}. Modeling a slide well therefore requires both identifying distinct tissue compartments and capturing how they interact, since the prognostic meaning of a tissue region depends on its context, for example lymphocytes adjacent to tumor versus within normal stroma~\citep{patchgcn}, and stromal context is itself prognostic~\citep{beck2011systematic}. Prototype-based methods have addressed tissue heterogeneity with partial success. ProtoSurv~\citep{protosurv} integrates tissue-type node attributes with prototype learning, but its reliance on supervised tissue classification limits it to cancers with fine-grained annotations. PANTHER~\citep{panther}, closest to our work, shows that unsupervised prototypes can phenotype slides without biological labels~\citep{96}, but treats prototypes as independent summary statistics without modeling relations between them. To our knowledge, existing methods do not separate the representation of distinct morphological patterns from the modeling of relationships between them within an annotation-free framework, despite tumor heterogeneity being a known driver of survival outcomes~\citep{88,96,heindl2015mapping}. MultiGraph-PA addresses this gap by combining unsupervised morphological subtype assignment, as in PANTHER, with subtype-specific spatial graph learning and prototype-conditioned inter-subtype relational attention, without the supervised tissue labels.

A second gap concerns interpretability. Explanations of survival models are essential for establishing trust and accountability when deep learning solutions is used in clinical practice, for two reasons: they allow pathologists to verify that predictions rely on meaningful tissue rather than artifacts, and they can reveal tissue patterns associated with patient outcome~\cite{border2022what,salahuddin2022transparency,howard2021site,patchgcn}.
 In practice, WSI-based survival models are interpreted almost exclusively through post-hoc attention heatmaps, which show \emph{where} a model focuses but neither describe those regions in pathological terms nor reliably reflect how the model reasons~\cite{tosun2020xai,hense2024xmil,lamane2026sage}. A natural route to interpretability is to build models around components that pathologists can recognize, so that the model's intermediate representations can be inspected in pathological terms~\cite{koh2020concept,tosun2020xai}. In survival prediction, where outcome depends on how tissue compartments interact, these components should be modeled together with the relationships between them. Following this principle, we present MultiGraph-PA, a morphology-aware graph neural network for WSI-based survival prediction that explicitly models morphological subtypes and the relationships between them. MultiGraph-PA works in three steps: it discovers \emph{morphological subtypes}, distinct tissue compartments identified from the data without annotations, by clustering foundation-model patch embeddings~\citep{uni}; models the spatial organization within each subtype with its own graph; and learns interactions between subtypes through Prototype-Conditioned Relational Attention (PCRA), in which learnable prototypes define how subtypes relate under survival supervision. Because the model operates on morphological subtypes rather than abstract features, it gives pathologists a shared vocabulary for engaging with its predictions at three levels: which morphological subtypes are present (subtype assignment), where within each subtype the model focused (intra-subtype gated attention), and how it related the subtypes to one another (PCRA attention). Existing methods offer at most part of this: MIL attention highlights patches without grouping them, homogeneous graph methods model spatial context without subtype structure, and prototype methods such as PANTHER summarize subtypes without modeling relations between them. Our key contributions are:
\begin{enumerate}
  \item \textbf{A morphology-aware hierarchical architecture.} MultiGraph-PA identifies morphological subtypes without tissue annotations, models each with its own spatial graph, and learns interactions between subtypes under survival supervision, so that pathologists can examine the model's computation in the same morphological terms they use to describe tissue.
  \item \textbf{Prototype-Conditioned Relational Attention (PCRA).} We propose an inter-subtype attention mechanism that conditions relations between subtypes on learnable prototypes, yielding subtype-level attention matrices that can be inspected and compared across patient groups.
  \item \textbf{A controlled benchmark and analysis.} We evaluate seven MIL, graph-based and prototype-based baselines under identical UNI features and protocols across six TCGA cohorts and an additional prostate TMA cohort, and show that subtype decomposition is the largest single source of improvement over homogeneous graph models.

\end{enumerate}

\section{Related Work}

\subsection{Graph Neural Networks in Computational Pathology}
Graph-based models capture local cell interactions and global tissue organization for survival prediction~\citep{603,604}, with PatchGCN~\citep{patchgcn} and DeepGraphConv~\citep{dgc} demonstrating their value in WSI analysis. However, standard GCNs assume homogeneity between connected nodes~\citep{14,15}, which breaks down when patches from morphologically distinct regions with different prognostic roles are linked in the same graph. Heterogeneous graph methods such as HEAT~\citep{heat} partially address this but rely on supervised cell-type annotations and do not jointly model intra- and inter-subtype interactions in an annotation-free manner.

\subsection{Prototype-Based Representation Learning}

Prototype-based methods have recently been explored in computational pathology to capture global 
representations that go beyond local patch interactions. PANTHER models histology images by learning 
prototype embeddings associated with tissue structures, while ProtoSurv extends this idea to survival 
prediction by introducing prototype-guided heterogeneous graphs in a supervised manner. These approaches highlight the value 
of prototypes for summarizing recurring morphological patterns and for providing more interpretable 
representations \citep{protosurv,panther}. Our work extends this direction by modeling relational interactions between morphological subtypes in an annotation-free framework.

\subsection{Interpretability in Computational Pathology}
\label{sec:rw_interp}
Most interpretability in computational pathology is post hoc: a model is trained as a black box and explanations are produced afterwards. At the patch level, gradient- and relevance-based methods such as Grad-CAM and layer-wise relevance propagation highlight the pixels or patches that drive a prediction~\cite{selvaraju2017gradcam,hense2024xmil}, while entity-graph methods built on cells and tissue regions aim for explanations closer to pathologists' terms~\cite{jaume2021quantifying}. At the slide level, interpretability is usually provided by MIL attention maps that highlight salient regions~\cite{abmil,lu2021clam}. Because these explanations are computed separately from, or after, the model's prediction, they may not faithfully reflect how the model actually reasons~\cite{hense2024xmil}. Such heatmaps highlight regions without explaining them in pathological terms, and explanation systems that structure analysis around tissue concepts, from nuclei to tissue structures to diagnostic regions, have been proposed so that decisions can be justified in pathologist-friendly terms. Subsequent studies have confirmed these limitations, showing that widely used MIL explanation methods, including attention heatmaps, regularly yield misleading results in histopathology, and that in attention-based survival models, heatmaps indicate \emph{where} a model focuses but not the histological meaning of those regions~\cite{tosun2020xai,hense2024xmil,lamane2026sage}.
Interpretable-by-design alternatives have begun to emerge, grounding predictions in handcrafted pathology features~\cite{kapse2024simil} or in interpretable graph node features~\cite{weers2026pixels}. MultiGraph-PA is related to this direction for survival prediction, but derives its inspectable units from data, as morphological subtypes discovered without annotations, and makes the interactions between them an explicit part of the computation.
\section{Methodology}
\label{sec:methods}
Modeling survival risk from WSIs requires capturing both local 
morphological context and global relational structure across 
distinct regions. MultiGraph-PA addresses this via a hierarchical 
multi-graph representation: subtype-specific graphs encode 
intra-subtype spatial interactions, while a higher-level mechanism 
models inter-subtype dependencies. Two concepts are central: 
morphological subtypes are data-driven patch groups from unsupervised 
clustering, without predefined tissue categories; prototypes are 
learnable, task-conditioned vectors, distinct from subtype 
assignments, defining how subtypes relate under survival supervision, 
observable through the inter-subtype attention matrices they condition 
rather than the vectors directly (Figure~\ref{fig:attention}). This 
distinction is maintained throughout.

\begin{figure*}[h!]
    \centering
    \includegraphics[width=\textwidth]{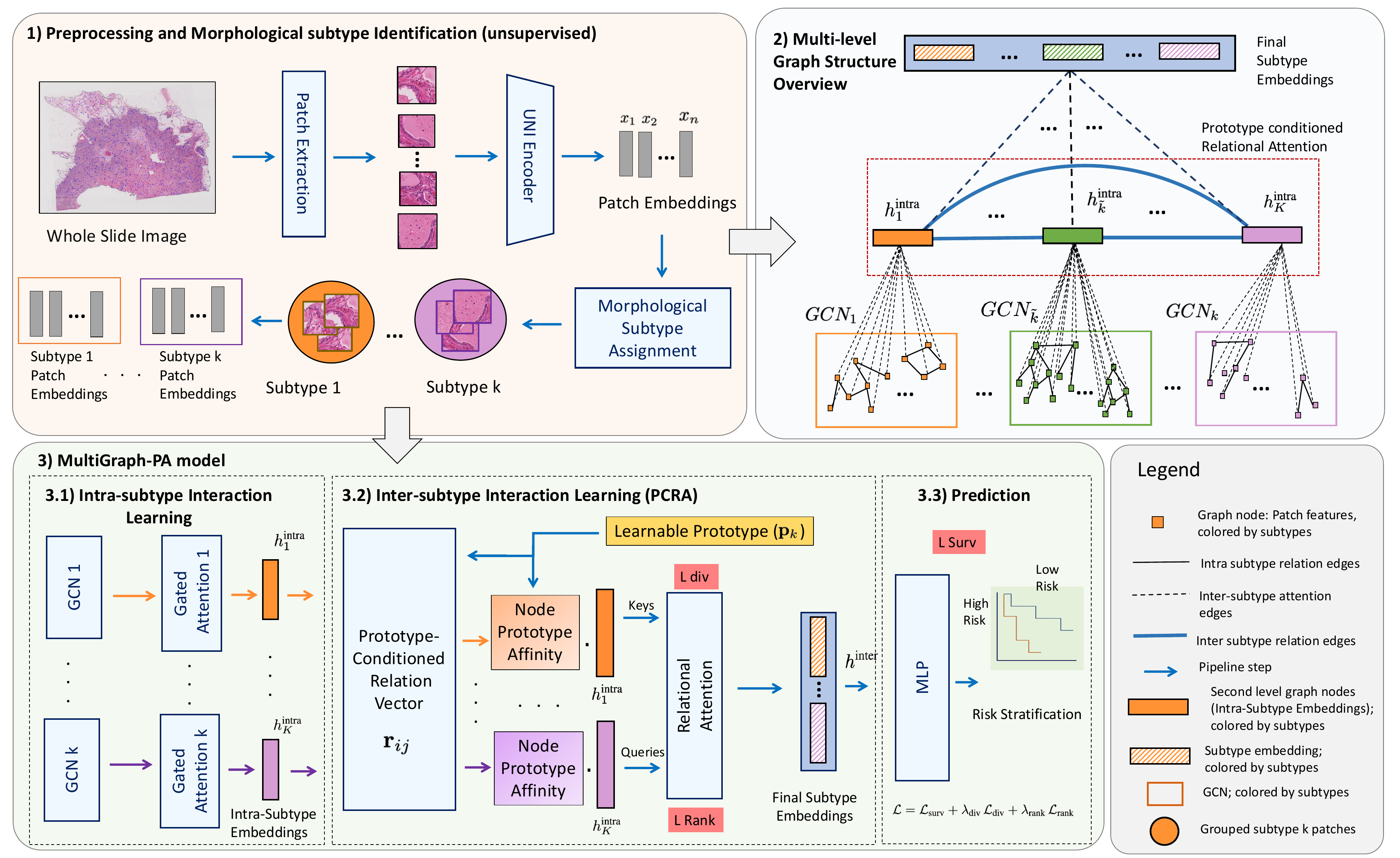}
   \caption{
MultiGraph-PA framework for WSI-based survival prediction. (1) Patches are encoded by UNI and assigned to morphological subtypes without predefined tissue labels. (2) Subtype-specific GCNs process each subtype independently, with aggregated embeddings $h_k^{\text{intra}}$ forming second-level graph nodes. (3.1) Intra-subtype interaction learning via GCN and gated attention. (3.2) Inter-subtype interaction learning via PCRA: prototype affinities condition edge attention to produce $h^{\text{inter}}$. (3.3) MLP predicts patient risk score for survival stratification. The model can be inspected by pathologists at three levels: (i) \emph{which} morphological subtypes are present (1); (ii) \emph{where} within each subtype the model focuses, via gated attention weights (3.1); and (iii) \emph{how} subtypes relate, via the $K{\times}K$ PCRA attention matrix (3.2). We analyze levels (i) and (iii) in this work.
            }

    \label{fig:overview}
\end{figure*}

Formally, let $\mathcal{G} = \{G_1, G_2, \ldots, 
G_K\}$ denote the set of subtype-specific graphs, 
where $K$ is the number of morphological subtypes 
and each $G_K = (V_K, E_K)$ contains nodes $V_K$ 
corresponding to patches assigned to subtype $K$ 
and edges $E_K$ encoding their spatial relationships. 
The objective is to learn a risk score function $f$ 
with trainable parameters $\theta$ that maps the 
multi-graph representation to a scalar survival 
risk score:
\vspace{-5pt}
\begin{equation}
R = f(\mathcal{G}; \theta)
\end{equation}
Figure~\ref{fig:overview} illustrates the overview 
of the proposed framework.

\subsection{Morphological Subtype Identification 
and Graph Construction}

\begin{figure}[h!]
\centering
\includegraphics[width=0.48\textwidth]{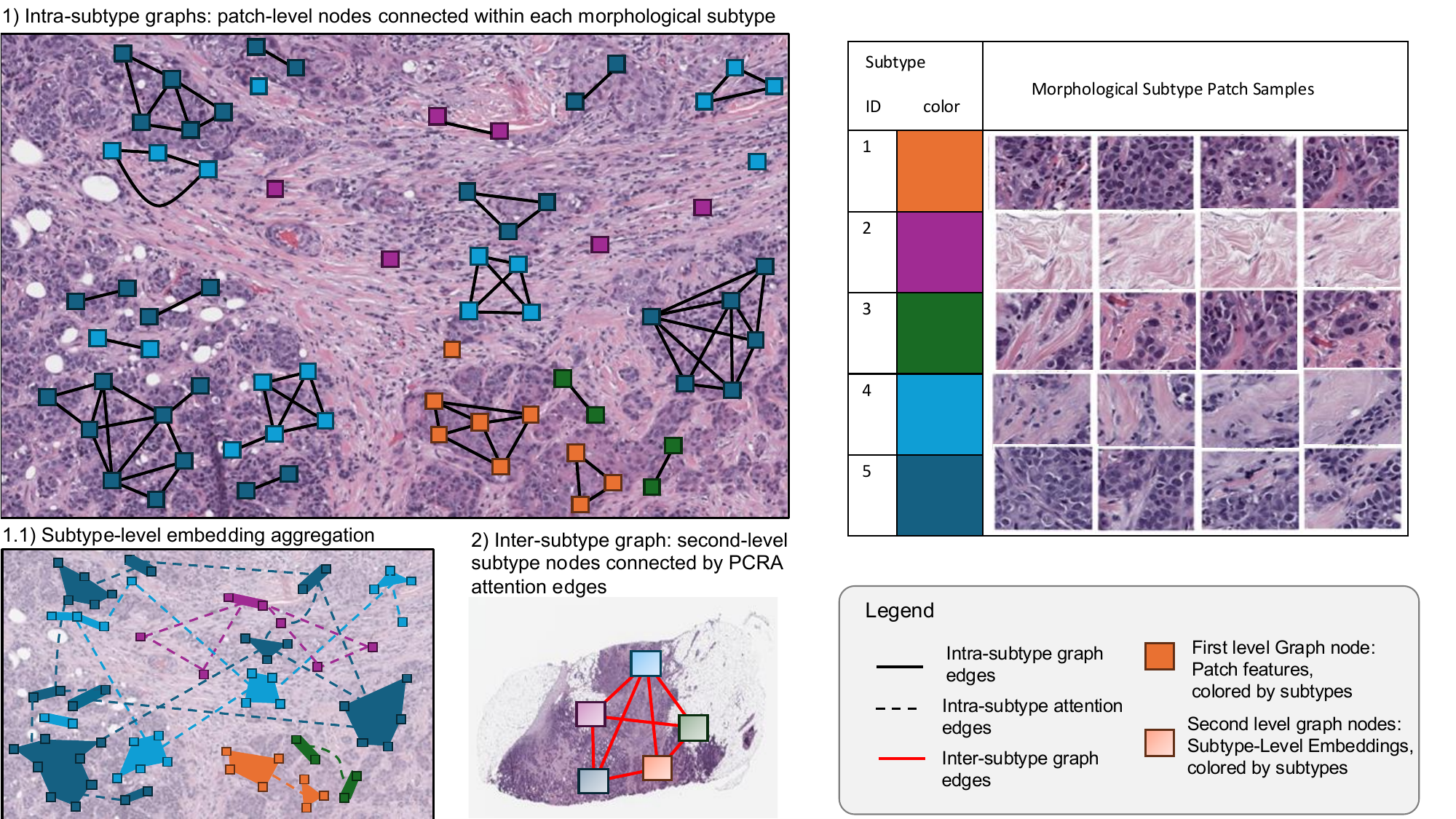}
\caption{Qualitative visualization of 
MultiGraph-PA on a BRCA WSI. 
(1) Patch-level nodes colored by 
subtype assignment, connected by 
nearest-neighbor edges within each subtype. 
(1.1) Gated attention aggregates patch nodes 
into subtype-level embeddings. (2) 
Second-level graph: subtype nodes connected 
by PCRA attention edges. Representative 
patches per subtype (right) selected by 
cosine similarity to subtype centroid. 
Node colors denote subtype identity.}

\label{fig:supp_graph}
\end{figure}
Each WSI is divided into non-overlapping patches. Patch-level 
embeddings are extracted using UNI~\citep{uni}, 
a pathology foundation model whose self-supervised 
pretraining places histologically similar patches 
close in embedding space, making it 
well-suited for morphology-driven subtype discovery. 
The resulting embeddings are packed into a node 
feature matrix $X = \{x_1, x_2, \ldots, x_n\} 
\in \mathbb{R}^{n \times d}$, where $x_i \in 
\mathbb{R}^d$ represents the embedding of the 
$i$-th patch, $n$ is the total number of patches, 
and $d$ is the embedding dimension.

To identify morphological subtypes in a purely 
data-driven manner, without assuming predefined 
tissue categories, we apply K-means clustering 
to the patch embeddings, consistent with 
established practice in data-driven WSI 
phenotyping. 
Each morphological subtype $S_k$ is defined as:
\vspace{-5pt}
\begin{equation}
S_k = \{x_i \mid c(i) = k\}, \quad 
S_k \in \mathbb{R}^{n_k \times d}
\end{equation}

where $c(i)$ denotes the cluster assignment function and $n_k$ is the number of patches assigned to subtype $k$, where subtype indices are 
derived independently per cohort and per fold. K-means is fit exclusively on 
patch embeddings from training set patients 
within each fold; cluster assignments for 
validation and test patients are obtained via 
the fitted model, 
ensuring no test patient information influences 
cluster centroid learning. We set $k{=}5$ following established practice of 
using a small number of morphological clusters in 
WSI survival prediction~\citep{yao2020deepattnmisl}, 
a range that captures the dominant morphological 
variation present across TCGA cohorts without 
over-segmenting the feature space. Rather than 
expecting cleanly separable clusters, K-means 
partitions the morphological feature space into 
coherent subregions that serve as relational 
anchors for PCRA, with boundaries determined 
entirely by the data. This choice is evaluated empirically via C-index ablation across 
$k \in \{3, 5, 7, 9\}$ (Supplementary Table 3), though performance is 
sensitive to $k$ overall (Sec.~5.2). As subtypes are defined purely by 
morphological appearance in embedding space 
rather than by biological category, we do not 
claim correspondence to specific tissue types. Morphological distinctiveness of the identified subtypes is qualitatively illustrated via patch visualizations in the Supplementary Material.
Intra-subtype graphs are constructed using 
spatial nearest neighbors via HNSW 
indexing~\citep{hnsw}, with $k{=}5$ nearest neighbors per patch, connecting only patches 
within the same morphological subtype to yield 
an undirected graph $G_k = (V_k, E_k)$ per 
subtype. Each patch is assigned to exactly one 
subtype, grouping spatially adjacent and 
morphologically similar patches into coherent 
communities (Fig.~\ref{fig:overview}(a)).




\subsection{Morphological Subtype-Aware Multi-Graph 
Model (MultiGraph-PA)}
MultiGraph-PA processes each WSI through a hierarchical two-level graph structure, motivated by evidence that the tumor microenvironment is spatially heterogeneous and that the prognostic value of cells depends on where they are located~\cite{heindl2015mapping}. At the first level, a separate GCN is instantiated per morphological subtype, allowing each subtype to learn its own aggregation behavior, since local spatial structure, not just cell density, can carry prognostic information~\cite{saltz2018spatial}. The benefit of this subtype decomposition is supported by our ablation (Sec.~\ref{sec:ablation}). At the second level, the aggregated intra-subtype embeddings become nodes in a higher-level inter-subtype graph, where Prototype-Conditioned Relational Attention (PCRA) models cross-subtype interactions under survival supervision, reflecting the context-dependence of tissue regions.Fig.~\ref{fig:supp_graph} provides a concrete instantiation of this hierarchical structure on a real BRCA WSI.

\textbf{Intra-Subtype Relation Learning.}
Let $G_k = (V_k, E_k)$ denote the graph 
representation of the $k$-th morphological subtype, 
where $V_k$ represents the patch nodes and $E_k$ 
represents edges formed by $k$-nearest neighbors 
in the spatial domain, resulting in an adjacency 
matrix $A_k$. At the WSI level $W_j$ with $n$ 
patches, the subtype-wise graph representation 
$G_j$ is defined as the union of subgraphs across 
all $K$ subtypes:
\vspace{-20pt}
\begin{equation}
G_j = (V, E) = \bigcup_{k=1}^{K} G_k, \quad G_k = (V_k, E_k).
\end{equation}

\begin{equation}
E_k(i,j) =
\begin{cases}
1 & \text{if } c(i) = c(j) = k, \\
0 & \text{otherwise}.
\end{cases}
\end{equation}

where $c(i)$ denotes the subtype assignment of 
patch $i$. The edge set $E_k$ encodes 
\textit{intra-subtype} connections, meaning an 
edge between patches $i$ and $j$ exists only if 
both belong to the same morphological subtype, 
ensuring message passing remains constrained 
within morphologically coherent 
regions~\citep{761}.

To process each subtype graph, we employ a 
separate Generalized Aggregation Network 
Convolution (GENConv)~\citep{762}, extending 
the message-passing framework across multiple 
subtypes. For each patch $i$ in subtype $k$, 
node updates follow:
\vspace{-5pt}
\begin{equation}
\begin{gathered}
h_i^{(l+1)} = \text{MLP} \left( h_i^{(l)} + 
\text{AGG}_k \left( \left\{ \text{ReLU}
(h_j^{(l)} + \varepsilon_{ji}^{(k)}) + 
\epsilon \right\} \right) \right) \\
\text{where } j \in \mathcal{N}_k(i)
\end{gathered}
\end{equation}

where $h_i^{(l)}$ is the node feature at layer 
$l$, $\mathcal{N}_k(i)$ is the neighborhood of 
patch $i$ within subtype $k$, and 
$\varepsilon_{ji}^{(k)}$ represents subtype-specific 
edge features. A separate GENConv is instantiated 
per subtype, allowing each to learn distinct 
spatial interaction rules within its assigned 
morphological subtype.

A gated attention mechanism then aggregates 
patch-level features within each subtype, 
enabling the model to focus on prognostically 
informative patches while suppressing irrelevant 
or noisy ones. Let $V_s = \{x_{s,1}, x_{s,2}, 
\ldots, x_{s,n_s}\}$ denote the set of patch 
embeddings belonging to subtype $s$, where 
$x_{s,i} \in \mathbb{R}^d$. For each patch 
embedding, we compute a gated attention score:

\vspace{-10pt}
\begin{equation}
a_{s,i} = w^\top\!\left(\tanh(W_a x_{s,i}) 
\odot \sigma(W_b x_{s,i})\right),
\end{equation}

where $W_a, W_b \in \mathbb{R}^{h \times d}$, 
$w \in \mathbb{R}^{h}$, $\tanh(\cdot)$ captures 
relevance, and $\sigma(\cdot)$ provides gating. 
Scores are normalized within each subtype and 
aggregated to form the intra-subtype embedding:
\vspace{-10pt}
\begin{equation}
h^{\text{intra}}_{s} = \sum_{i=1}^{n_s} 
\frac{\exp(a_{s,i})}{\sum_{j=1}^{n_s} 
\exp(a_{s,j})} \, x_{s,i}.
\end{equation}

Each subtype $s$ is thus represented by a single 
embedding $h^{\text{intra}}_{s}$ that summarizes 
its prognostically relevant morphological context.

\textbf{Inter-Subtype Relation Learning.}
The intra-subtype embeddings 
$\{h^{\text{intra}}_s\}_{s=1}^{K}$ serve as 
nodes in a higher-level inter-subtype graph, 
where each node represents an entire 
morphological subtype rather than an individual 
patch, transitioning from patch-level to 
subtype-level representation. This construction 
explicitly models relational structure across 
morphologically distinct regions, a capability 
absent in standard homogeneous graph methods. 
Inter-subtype interactions are modeled by 
Prototype-Conditioned Relational Attention 
(PCRA), detailed in the following section, 
producing final subtype embeddings 
$h^{\text{inter}}$. Fig.~\ref{fig:supp_graph} 
illustrates this two-level node structure on 
a real BRCA WSI.


\subsection{Prototype-Conditioned Relational 
Attention (PCRA).}

\textbf{Learnable prototypes.}
MultiGraph-PA maintains a set of $M$ learnable 
prototype vectors $\{\mathbf{p}_m\}_{m=1}^M$, 
$\mathbf{p}_m \in \mathbb{R}^d$, optimized 
end-to-end under survival supervision. These 
prototypes are distinct from the morphological 
subtype assignments produced by unsupervised 
clustering: subtypes define what morphological 
groups exist in the data, while prototypes define 
how those groups relate to each other under 
survival supervision, an effect observable through the inter-subtype attention matrices they condition rather than through the prototype vectors directly (Figure~3). In standard graph or multi-head attention, the relation between two subtypes is computed only from their own embeddings, independently for each patient. PCRA instead routes every relation through a bipartite structure between subtypes and a small set of prototypes shared across all patients, so inter-subtype interactions are expressed through a common, finite set of relation types learned under survival supervision. Subtypes thus define \emph{which} tissue groups exist, while prototypes define \emph{how} those groups relate, and because the relation types are shared, attention matrices are comparable across patients (Sec.~4.5).

\textbf{Node-prototype affinity.}
The node-prototype affinity measures how strongly each morphological 
subtype embedding aligns with each learnable prototype, 
determining which interaction pattern that subtype will express 
in the relational attention. Let $\mathbf{h}_i \in \mathbb{R}^d$ denote node $i$'s embedding 
($= h_i^{\text{intra}}$ from Sec.~3.2). MultiGraph-PA computes 
its affinity to each prototype:
\begin{equation}
    \phi_{im} = (W_h \mathbf{h}_i)^\top 
    (W_p \mathbf{p}_m), \quad m = 1,\dots,M,
 \label{eq:affinity_score}
\end{equation}
and normalizes these scores into a prototype 
affinity distribution:
\begin{equation}
    \alpha_{im} = \frac{\exp(\phi_{im} / \tau)}
    {\sum_{m'=1}^M \exp(\phi_{im'} / \tau)}, 
    \quad 
    \boldsymbol{\alpha}_i = [\alpha_{i1}, 
    \dots, \alpha_{iM}].
    \label{eq:affinity_dist}
\end{equation}
where $W_h, W_p \in \mathbb{R}^{d' \times d}$ 
are learnable projections, $\tau > 0$ is a 
temperature parameter controlling the sharpness 
of prototype affinity distributions , 
and $\boldsymbol{\alpha}_i$ is a soft assignment 
of node $i$ over the learned prototype space.

\textbf{Prototype-conditioned relation vector.}
For node $i$, MultiGraph-PA computes a relation 
context as a soft combination of the $M$ prototype 
vectors, weighted by node $i$'s own prototype 
affinities:
\vspace{-15pt}
\begin{equation}
    \bar{\mathbf{r}}_i = \sum_{m=1}^M \alpha_{im}\, \mathbf{p}_m.
    \label{eq:relctx}
\end{equation}
Query and key vectors $\mathbf{q}_i, \mathbf{k}_i$ are 
obtained by concatenating each node's embedding with 
its relation context and passing the result through a 
small feed-forward network with output dimension $d$; a learned bilinear gate 
$g_{ij}$ additionally scores each pair using node $i$'s 
relation context and node $j$'s embedding. Note that inter-subtype interaction here is relational (via 
prototype affinity), not spatial (e.g., adjacency or distance). These combine 
into the inter-subtype attention matrix, which in turn 
updates each node's embedding:
\vspace{-8pt}
\begin{align}
    A^{\text{inter}}_{ij} &= \mathrm{softmax}_j\!\left(\frac{\mathbf{q}_i^\top \mathbf{k}_j}{\sqrt{d}} + g_{ij}\right), 
    \label{eq:attn}\\
    \mathbf{h}^{\text{inter}}_i &= \text{LayerNorm}\Big(\mathbf{h}_i + \textstyle\sum_j A^{\text{inter}}_{ij}\, \mathbf{h}_j\Big).
    \label{eq:hinter}
\end{align}

The $K$ inter-subtype embeddings are aggregated into a single 
slide-level representation via learned attention pooling, before the 
final MLP predicts patient risk.

\textbf{Prototype Regularization.}
Two auxiliary losses supervise the inter-subtype attention mechanism.
First, a diversity loss prevents the learnable prototypes from collapsing 
to redundant representations by penalizing pairwise cosine similarity:
\vspace{-15pt}
\begin{equation}
\mathcal{L}_{\text{div}} = 
\frac{1}{M(M-1)} \sum_{m \neq m'} 
\left( \frac{\mathbf{p}_m^\top \mathbf{p}_{m'}}{\|\mathbf{p}_m\| \|\mathbf{p}_{m'}\|} \right)^2,
\end{equation}
where $M=6$ is the number of prototypes providing sufficient capacity to represent diverse 
inter-subtype interaction patterns across $K=5$ morphological subtypes 
while the diversity loss $\mathcal{L}_{\text{div}}$ prevents prototype redundancy. $\mathbf{p}_m \in \mathbb{R}^d$ denotes the $m$-th prototype embedding.
Second, a pairwise ranking loss directly supervises the inter-subtype 
attention matrix with survival signal. A linear scorer $\phi$ maps the 
flattened attention matrix to a scalar risk score $\hat{r} = \phi(\text{vec}(A^{\text{inter}}))$, 
and the ranking loss encourages patients with earlier confirmed events 
to produce higher scores than patients with later confirmed events or 
longer follow-up, restricting comparisons to pairs whose relative risk 
ordering can be determined from the observed data:
\begin{equation}
\mathcal{L}_{\text{rank}} = 
\frac{1}{|\mathcal{P}|} \sum_{(i,j) \in \mathcal{P}} 
\max\!\left(0,\, \hat{r}_j - \hat{r}_i + m_0\right),
\end{equation}
where $\delta_i \in \{0,1\}$ is the event indicator and $t_i$ the observed 
survival time for patient $i$, and

\vspace{-5pt}
$$\mathcal{P} = \{(i,j) : \delta_i = 1,\ t_i < t_j\}$$
is the set of censoring-aware comparable pairs: a confirmed event at 
$i$ determines the earlier-risk patient, and the comparison patient $j$ 
is either observed to fail later or censored no earlier than 
that event, ensuring relative ordering is only supervised where it can 
be reliably inferred from the data. By construction, pairs involving 
two censored patients, or a censored patient observed for less time 
than the other's confirmed event, are never included, since $\delta_i=1$ 
is required. $m_0=0.5$ is the margin.

\vspace{5pt}
\textbf{Training Objective.}
The model is optimized with a combined loss:
\vspace{-5pt}
\begin{equation}
\mathcal{L} = \mathcal{L}_{\text{surv}} 
+ \lambda_{\text{div}}\, \mathcal{L}_{\text{div}} 
+ \lambda_{\text{rank}}\, \mathcal{L}_{\text{rank}},
\end{equation}



where $L_{surv}$ is the Cox partial negative log-likelihood [17], 
with $t_i$, $\delta_i \in \{0,1\}$, and $\hat{r}_i$ denoting observed 
survival time, event indicator, and predicted risk score, respectively.

$\mathcal{L}_{\text{div}}$ penalizes 
pairwise cosine similarity between learnable 
prototype vectors to prevent representational 
collapse, and $\mathcal{L}_{\text{rank}}$ is a 
pairwise ranking loss that directly supervises 
the inter-subtype attention matrix with survival 
signal, encouraging patients with earlier observed events to produce higher attention risk scores. We set $\lambda_{\text{div}}{=}0.001$ and $\lambda_{\text{rank}}{=}0.1$. Hyperparameters and loss weights are 
detailed in the supplementary material.

\section{Experiments and Results}

\subsection{Datasets and Implementation Details}
\label{sec:imm}
\textbf{Datasets.} We evaluate MultiGraph-PA 
on six TCGA cancer cohorts~\citep{tcga}: Clear 
Cell Renal Cell Carcinoma (KIRC, $n{=}299$), 
Lung Squamous Cell Carcinoma (LUSC, $n{=}447$), 
Pancreatic Adenocarcinoma (PAAD, $n{=}208$), 
Stomach Adenocarcinoma (STAD, $n{=}375$), 
Breast Invasive Carcinoma (BRCA, $n{=}1064$), 
and Colon Adenocarcinoma (COAD, $n{=}441$).

\textbf{ Implementation Details.} WSIs are divided into 
non-overlapping patches of $224 \times 224$ 
pixels at $20\times$ magnification. Patch 
embeddings are extracted using the UNI foundation 
model~\citep{uni} and fixed throughout training, within each cohort and fold 
independently, with subtype assignments fixed 
prior to graph construction. Clustering centroids are learned solely from training fold patients. 
This train-only fitting protocol prevents test-patient embeddings 
from influencing cluster-centroid learning by design; our leakage 
sensitivity analysis (Supplementary Material) additionally shows that 
a deliberately leaky alternative (fitting on train+test) does not 
produce a consistent performance advantage. Models are optimized using 
the combined survival objective described in 
Sec.~\ref{sec:methods}, with the Adam optimizer 
and learning rate $2\times10^{-4}$. All 
experiments are conducted on an NVIDIA RTX 
2080 GPU using PyTorch~\citep{torch}. We employ 5-fold 
cross-validation stratified by patient, repeated 
across 5 random seeds. Performance is measured using the concordance 
index (C-index), where reported standard deviations are computed 
across folds. Full hyperparameter details and computational 
cost analysis, including parameter count, 
training and inference time compared against 
baselines, are provided in the Supplementary 
Material.

\subsection{Evaluation Metric} 
The concordance index (c-index) \citep{466} compares hazard ranking 
quality across methods, ranging from 0 to 1 (higher is better). We 
additionally assess risk group stratification via Kaplan-Meier (KM) 
\citep{47} curves, reporting the log-rank $p$-value (statistical 
significance) and hazard ratio (HR, relative risk between predicted 
high- and low-risk groups).


\subsection{Comparison with State-of-the-Art }
To evaluate the effectiveness of MultiGraph-PA, 
we compare it against a diverse set of 
state-of-the-art survival prediction baselines: 
(1) classical MIL approaches: ABMIL~\citep{abmil}, 
DeepMIL~\citep{abmil}, and VarMIL~\citep{varmil}; 
(2) homogeneous GNN-based methods: 
PatchGCN~\citep{patchgcn} and 
DeepGraphConv~\citep{dgc}; 
(3) prototype-based models: 
ProtoSurv~\citep{protosurv}, a heterogeneous 
graph model incorporating tissue-type 
supervision, and PANTHER~\citep{panther}, 
an unsupervised prototype-based method that 
learns morphological representations without 
predefined labels. All baselines are 
reimplemented under identical conditions, 
including patient-stratified 5-fold 
cross-validation splits, UNI patch 
embeddings~\citep{uni}, and the same training 
and evaluation protocol, ensuring all results 
are directly comparable across methods.

\subsection{Results}
Table~\ref{tab:cindex_six} reports C-index across six TCGA cohorts.
MultiGraph-PA with $k{=}5$ achieves the best or tied-best result in five of six cohorts, with statistically significant improvements over the strongest baseline in LUSC, PAAD and BRCA (paired $t$-test, $p<0.05$). ABMIL slightly outperforms our model on KIRC, but MultiGraph-PA achieves the highest unweighted mean C-index across cohorts (0.64), consistent with the benefit of integrating intra- and inter-subtype interactions in our subtype-aware multi-graph design.
Beyond WSIs, MultiGraph-PA also applies to tissue microarrays (TMAs). On an additional prostate cancer TMA cohort of 487 patients from the Vancouver Prostate Centre, trained and evaluated within the cohort, it achieves a C-index of 0.64, compared with 0.56 for PatchGCN and 0.54 for DeepGraphConv, and significantly separates high- and low-risk patients with a log-rank $p$-value of 0.011. Details are provided in Appendix~H.

\begin{table*}[h!]
\centering
\caption{C-index performance (mean$\pm$std) across six TCGA cancer cohorts. All baselines reimplemented under identical conditions (Sec.~\ref{sec:imm}). \underline{Underline}: column best; \textbf{bold}: overall best. $\dagger$: prototype-based (ProtoSurv$^\dagger$ omitted for KIRC and STAD; no public prototypes found for these cohorts). $\ast$: $p<0.05$, paired $t$-test vs. strongest baseline computed independently per cohort, matched fold/seed, 5-fold $\times$ 5-seed, $n{=}25$}
\label{tab:cindex_six}
\begin{tabular}{lcccccc}
\toprule
\textbf{Model} & KIRC & LUSC & PAAD & STAD & BRCA & COAD \\
\midrule
\small DeepMIL       & \small 0.67{\scriptsize$\pm$0.02} & \small 0.55{\scriptsize$\pm$0.05} & \small 0.51{\scriptsize$\pm$0.07} & \small 0.50{\scriptsize$\pm$0.07} & \small 0.56{\scriptsize$\pm$0.06} & \small 0.57{\scriptsize$\pm$0.05} \\
\small ABMIL         & \small\underline{0.72{\scriptsize$\pm$0.02}} & \small 0.56{\scriptsize$\pm$0.04} & \small 0.58{\scriptsize$\pm$0.03} & \small 0.58{\scriptsize$\pm$0.05} & \small 0.62{\scriptsize$\pm$0.07} & \small 0.66{\scriptsize$\pm$0.05} \\
\small VarMIL        & \small 0.69{\scriptsize$\pm$0.04} & \small 0.53{\scriptsize$\pm$0.05} & \small 0.56{\scriptsize$\pm$0.03} & \small 0.55{\scriptsize$\pm$0.03} & \small 0.64{\scriptsize$\pm$0.05} & \small 0.60{\scriptsize$\pm$0.04} \\
\small PatchGCN      & \small 0.71{\scriptsize$\pm$0.01} & \small 0.59{\scriptsize$\pm$0.05} & \small 0.54{\scriptsize$\pm$0.06} & \small 0.59{\scriptsize$\pm$0.06} & \small 0.55{\scriptsize$\pm$0.07} & \small 0.54{\scriptsize$\pm$0.02} \\
\small DeepGraphConv & \small 0.65{\scriptsize$\pm$0.02} & \small 0.59{\scriptsize$\pm$0.03} & \small 0.58{\scriptsize$\pm$0.05} & \small 0.60{\scriptsize$\pm$0.04} & \small 0.56{\scriptsize$\pm$0.06} & \small 0.65{\scriptsize$\pm$0.05} \\
\small PANTHER$\dagger$ & \small 0.70{\scriptsize$\pm$0.03} & \small 0.59{\scriptsize$\pm$0.01} & \small 0.59{\scriptsize$\pm$0.02} & \small 0.59{\scriptsize$\pm$0.02} & \small 0.64{\scriptsize$\pm$0.01} & \small 0.58{\scriptsize$\pm$0.03} \\
\small ProtoSurv$\dagger$ & \small -- & \small 0.58{\scriptsize$\pm$0.04} & \small 0.58{\scriptsize$\pm$0.03} & \small -- & \small 0.62{\scriptsize$\pm$0.01} & \small 0.55{\scriptsize$\pm$0.07} \\
\midrule
\small MultiGraph-PA & \small\textbf{0.71{\scriptsize$\pm$0.03}} & \small\textbf{0.60{\scriptsize$\pm$0.02} $\ast$} & \small\textbf{0.62{\scriptsize$\pm$0.02} $\ast$} & \small\textbf{0.61{\scriptsize$\pm$0.04}} & \small\textbf{0.66{\scriptsize$\pm$0.03} $\ast$} & \small\textbf{0.66{\scriptsize$\pm$0.01}} \\
\bottomrule
\end{tabular}
\end{table*}

\subsection{Inspection of Learned Inter-Subtype Interactions}

\begin{figure*}[h]
    \centering
    \includegraphics[width=0.95\textwidth]{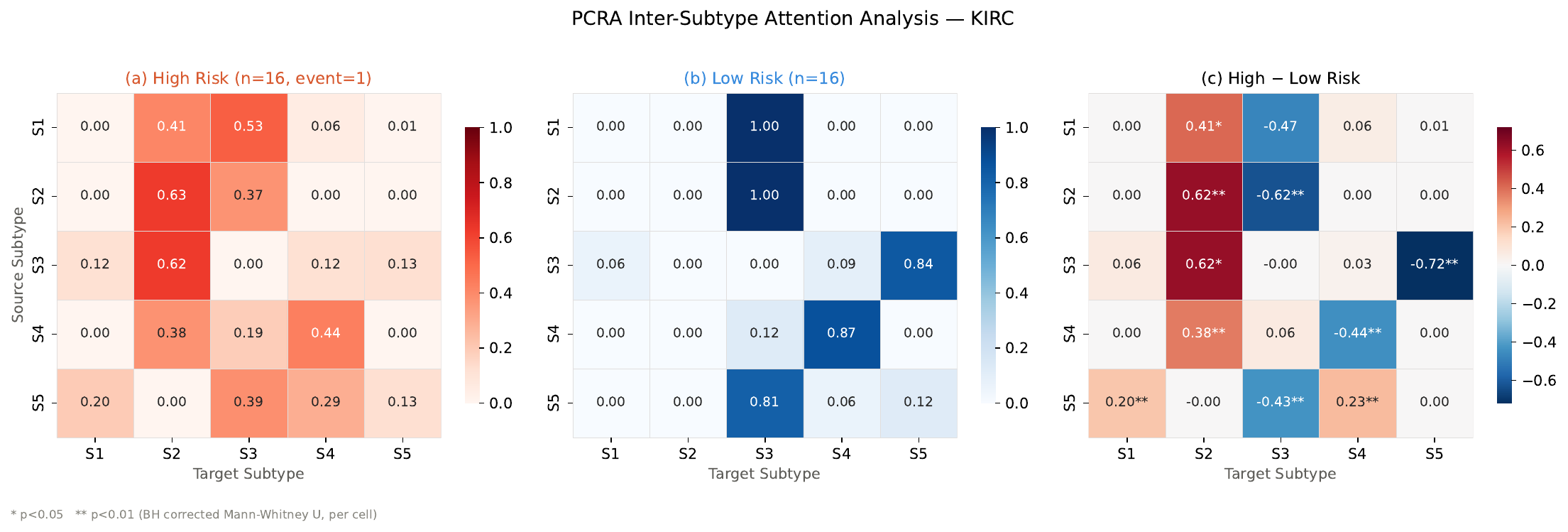}
    \caption{
  PCRA inter-subtype attention analysis 
for KIRC ($n{=}16$ per group). (a) High-risk 
), (b) low-risk (median split of predicted risk), and 
(c) difference (High $-$ Low Risk). Entry 
$(i,j)$ represents mean attention weight from 
$S_i$ to $S_j$. $S_1$--$S_5$ are 
morphologically distinct patch groups derived 
independently per cohort and fold. 
$^*p{<}0.05$, $^{**}p{<}0.01$ (Mann-Whitney 
U, Benjamini-Hochberg corrected). Equivalent 
figures for all cohorts in Appendix.
    }
    \label{fig:attention}
\end{figure*}

\begin{figure*}[h]
    \centering
    \captionsetup[figure]{aboveskip=0pt, belowskip=0pt}
    \includegraphics[width=\textwidth, height=0.2\textheight, keepaspectratio=false]{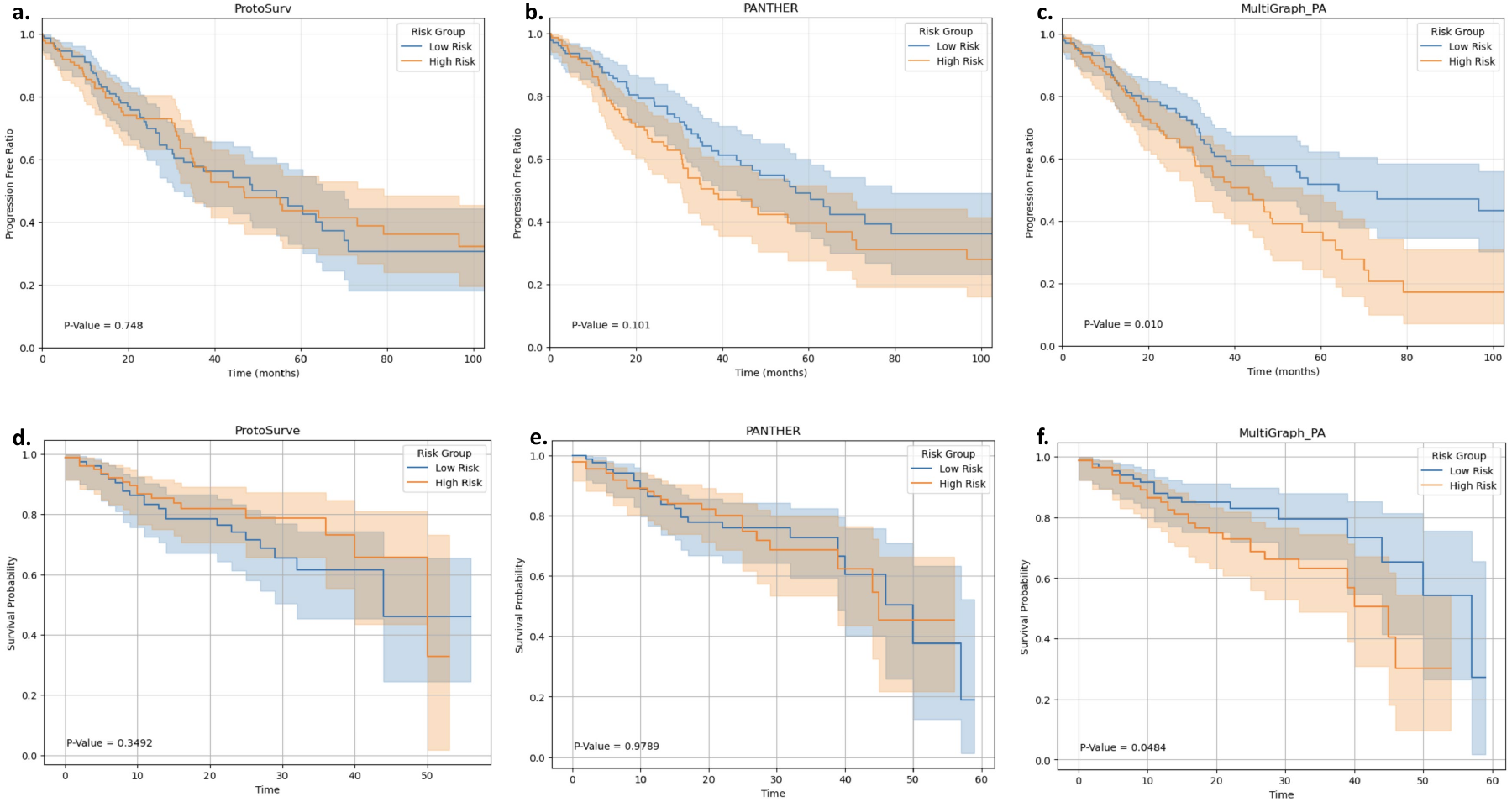}
    \caption{Kaplan-Meier survival curves for LUSC (top row, panels a--c) and COAD (bottom row, panels d--f), comparing ProtoSurv, PANTHER, and MultiGraph-PA respectively. Patients are stratified into high- and low-risk groups using the median predicted risk score. Log-rank 
$p$-values are annotated within each panel. Shaded areas indicate 95\% confidence intervals.}
    \label{fig:kmc}
\end{figure*}

Inter-subtype attention is an intrinsic part of MultiGraph-PA, so it can be inspected directly. We examine whether PCRA captures interaction patterns that differ between patient groups by extracting the $5{\times}5$ attention matrix produced by PCRA per test patient, where 
entry $(i,j)$ represents the attention weight 
from morphological subtype $S_i$ to $S_j$. 
$S_1$--$S_5$ are morphologically distinct patch 
groups identified via unsupervised clustering 
in the UNI embedding space without predefined 
tissue-type labels. Because subtypes are discovered independently per cohort and fold, the same index (e.g., S2) does not refer to the same tissue pattern across cohorts or folds.
We average attention matrices separately for high- and low-risk patients, defined by a median split of predicted risk scores as in Sec.~4.6, within the best-performing fold of each cohort (fold 2 for KIRC, Figure~\ref{fig:attention}). Groups are balanced by random subsampling prior to comparison. Per-cell statistical significance is assessed using the 
Mann-Whitney U test~\cite{mann1947test} applied independently 
to each of the 25 attention cells, with Benjamini-Hochberg 
correction~\cite{benjamini1995controlling} applied across all 
cells to control the false discovery rate. 

Figure~\ref{fig:attention} presents the full inter-subtype 
attention analysis for KIRC ($n=16$ per group), the 
cohort exhibiting the strongest and most statistically significant 
risk-discriminative patterns. Panel (a) shows the mean attention 
matrix for high-risk patients, panel (b) for low-risk patients, 
and panel (c) their difference (High $-$ Low Risk), revealing systematic 
differences in inter-subtype attention patterns 
between high- and low-risk patients. Attention sparsity across certain subtype pairs 
indicates that PCRA selectively emphasizes a subset of inter-subtype interactions rather than 
attending uniformly across all subtype 
combinations.

In KIRC, high-risk patients redistribute attention toward $S_2$ ($S_2{\to}S_2{=}0.63$, $S_3{\to}S_2{=}0.62$, $S_4{\to}S_2{=}0.38$; all gains significant, $p{<}0.01$), whereas low-risk patients maintain compartmentalized, tumour-centric interactions: $S_3$ acts as a self-contained hub ($S_1{\to}S_3{=}1.00$, $S_2{\to}S_3{=}1.00$, $S_5{\to}S_3{=}0.81$), $S_4$ shows strong self-attention ($S_4{\to}S_4{=}0.87$), and $S_1$/$S_2$ receive negligible attention. The largest risk-discriminative shift is the loss of $S_3{\to}S_5$ attention ($\Delta{=}{-}0.72$, $p{<}0.01$).
Patch review ($S_1$: RCC (pale), denser, more granular; $S_2$: stroma/collagen with vessels; $S_3$: clear-cell RCC with more vasculature; $S_4$: tubular structures; $S_5$: clear-cell RCC) shows that $S_2$ corresponds to non-tumour stroma, while $S_1$, $S_3$, and $S_5$ are morphologically distinct variants of tumour (patches reviewed by a domain specialist). High-risk attention shifts toward stroma ($S_2$), while low-risk attention remains concentrated among tumour subtypes ($S_3{\leftrightarrow}S_5$), a pattern broadly consistent with known adverse histologic correlates of ccRCC progression, including tumour necrosis~\cite{guo2025necrosis}. Equivalent patch-level analyses for the remaining cohorts are provided in the Appendix~C.

Notably, $S_3$ and $S_5$ form a reciprocal high-attention loop in low-risk patients ($S_5{\to}S_3{=}0.81$, $S_3{\to}S_5{=}0.84$).

\vspace{-5pt}
\subsection{Patient Risk Stratification}

C-index results across all six cohorts are 
reported in Table~\ref{tab:cindex_six}. 
Figure~\ref{fig:kmc} presents Kaplan-Meier 
survival curves comparing MultiGraph-PA and prototype-based methods  on LUSC and COAD, 
the cohorts achieving statistically significant 
risk group separation with MultiGraph-PA 
(log-rank $p < 0.05$), with shaded areas 
indicating 95\% confidence intervals. Patients 
are stratified into high- and low-risk groups 
using the median predicted risk score from 
aggregated out-of-fold predictions. 
MultiGraph-PA consistently achieves significant 
survival differences between risk groups across 
both cohorts, with an average hazard ratio of 
$\text{HR}{=}1.70$, confirming meaningful separation 
between predicted risk groups. 

Statistically significant risk stratification 
($p<0.05$) is achieved on three of six cohorts 
(KIRC, LUSC, COAD). On the remaining cohorts 
(PAAD, STAD, BRCA), MultiGraph-PA shows 
directionally consistent risk separation that 
does not reach statistical significance at this 
sample size. Log-rank $p$-values, hazard ratios for all six 
cohorts are provided in the Supplementary Material.

\section{Ablation Studies}
\label{sec:ablation}

\subsection{Main Components}

Ablation experiments are conducted on three 
representative cohorts (LUSC, PAAD, BRCA) 
selected to cover diverse cancer types and 
varying levels of survival prediction 
difficulty.

\vspace{-10pt}
\begin{table}[h!]
\centering
\caption{Ablation study on main components 
of MultiGraph-PA: C-index (mean$\pm$std). 
\underline{Underline}: best result.}
\label{tab:gnn_variants_part1}
\footnotesize
\begin{tabular}{lccc}
\toprule
\textbf{Method} & LUSC & PAAD & BRCA \\
\midrule
\small w/o Subtypes ($K{=}1$) & \small 0.58{\scriptsize$\pm$0.04} & \small 0.56{\scriptsize$\pm$0.06} & \small 0.61{\scriptsize$\pm$0.05} \\
\small w/o GatedAtten & \small 0.59{\scriptsize$\pm$0.02} & \small 0.56{\scriptsize$\pm$0.03} & \small 0.65{\scriptsize$\pm$0.04} \\
\small w/o PCRA & \small 0.59{\scriptsize$\pm$0.01} & \small 0.59{\scriptsize$\pm$0.05} & \small 0.64{\scriptsize$\pm$0.04} \\
\midrule
\small MultiGraph-PA & \small\underline{0.60{\scriptsize$\pm$0.02}} & \small\underline{0.62{\scriptsize$\pm$0.02}} & \small\underline{0.66{\scriptsize$\pm$0.03}} \\
\bottomrule
\end{tabular}
\end{table}


To assess the contribution of each component, 
we conduct ablation experiments by systematically 
removing or replacing key modules. The 
\textit{w/o GatedAtten} variant removes gated 
attention during intra-subtype patch aggregation. 
The \textit{w/o PCRA} variant 
replaces PCRA with standard GATConv attention, 
removing the prototype-conditioned relation 
vector $\mathbf{r}_{ij}$ while retaining the 
inter-subtype graph attention structure, 
isolating the specific contribution of 
prototype conditioning.
The \textit{w/o Subtypes ($K{=}1$)} variant replaces 
separate subtype-specific GCNs with a single 
shared GCN applied uniformly across all 
subtypes to evaluate the benefit of using multiple GCNs over a single shared GCN.

As shown in Table~\ref{tab:gnn_variants_part1}, 
all three components contribute to performance 
across cohorts. Removing gated attention leads 
to notable drops in BRCA and PAAD, reflecting 
its role in suppressing uninformative patches 
during intra-subtype aggregation. The 
\textit{w/o PCRA} variant, which replaces 
prototype-conditioned relational attention with 
standard GATConv, shows consistent performance 
degradation compared to the full model.
The \textit{w/o Subtypes ($K{=}1$)} variant shows 
the largest drops across cohorts, suggesting that separate subtype-specific GCNs learn distinct spatial interaction rules that a 
single shared kernel cannot capture. 

\subsection{Effect of Number of Morphological 
Subtypes}

To examine sensitivity to the number of morphological subtypes, we 
evaluate $k \in \{3,5,7,9\}$ (Supplementary Table~3). $k{=}5$ achieves 
the highest C-index in the majority of cohorts; increasing $k$ beyond 
5 tends to degrade performance, most notably for BRCA 
(0.66$\to$0.54 at $k{=}9$), though PAAD shows the opposite trend, 
improving slightly at $k{=}9$. This indicates sensitivity to $k$ is 
cohort-dependent rather than uniform. Extending to $k{=}3$ across 
four cohorts, PAAD and LUSC perform 1--2\% better under $k{=}5$, KIRC 
performs slightly better under $k{=}3$, and STAD is unchanged. Taken 
together, $k{=}5$ offers a reasonable default, but the optimal $k$ 
varies by cohort, and cohort-specific $k$ selection remains a natural 
direction for future work.



\section{Limitations}
Subtypes are obtained by K-means before training, the best $k$ varies by cohort, and subtype indices are not aligned across cohorts or folds. Their tissue descriptions rely on qualitative review by a single domain specialist rather than formal pathological annotation. Attention weights reflect association rather than causation and have not been tested for faithfulness; the ranking loss encourages attention to differ between risk groups, but not which subtypes carry these differences.

\vspace{-2mm}
\section{Conclusion}
We present MultiGraph-PA, a morphology-aware hierarchical graph neural network for whole-slide image survival prediction that explicitly models morphological heterogeneity without relying on predefined tissue annotations. MultiGraph-PA identifies morphological subtypes by unsupervised clustering of foundation-model patch embeddings, learns their spatial organization with subtype-specific graphs, and captures inter-subtype relationships through Prototype-Conditioned Relational Attention (PCRA), yielding an explicit representation of both within-subtype organization and relationships across morphological patterns. By grounding survival prediction in morphological subtypes and their learned interactions, MultiGraph-PA enables inspection of which subtypes are present, where the model focuses within each, and how inter-subtype relations vary with predicted risk, providing a shared vocabulary between pathologists and deep learning models for clinical prediction. Across six TCGA cohorts, it achieves the highest mean C-index compared with seven baselines, with statistically significant improvements over the strongest baseline in three cohorts. These results highlight the value of morphology-aware relational representation learning, explicitly modeling morphological subtypes and the relationships between them, for WSI-based survival prediction.

{
    \small
    \bibliographystyle{ieeenat_fullname}
    \bibliography{main}
}

\appendix
\section*{Appendix}
\section{Hyperparameters and Implementation 
Details}
Table~\ref{tab:hyperparams} reports all 
hyperparameters used in our experiments.

\begin{table}[h!]
\centering
\caption{Hyperparameter settings used 
in all experiments.}
\label{tab:hyperparams}
\begin{tabular}{ll}
\toprule
\textbf{Hyperparameter} & \textbf{Value} \\
\midrule
Learning rate & $2\times10^{-4}$ \\
Optimizer & Adam \\
Temperature $\tau$ & $1/\sqrt{d}$ ($=1/32$, $d{=}1024$) \\
Epochs & $15$ \\
$\lambda_{\text{div}}$ & $0.001$ \\
$\lambda_{\text{rank}}$ & $0.1$ \\
Spatial neighborhood radius $r$ & $5$ \\
\bottomrule
\end{tabular}
\end{table}

\section{Computational Cost Analysis}
Table~\ref{tab:compute} reports model 
complexity and estimated inference time 
per WSI for MultiGraph-PA and two 
representative baselines, measured on 
an NVIDIA GeForce RTX 3090. MultiGraph-PA 
requires 353.9 GFLOPs and 21.67M 
parameters, placing it between the 
lightweight PatchGCN (30.5 GFLOPs, 
1.19M parameters) and the more complex 
ProtoSurv (627.3 GFLOPs, 39.1M 
parameters). Inference time per WSI 
is approximately 0.25 seconds, 
comparable to PatchGCN (0.12s) and 
faster than ProtoSurv (0.29s), 
demonstrating that the additional 
expressivity of the multi-graph design 
and PCRA mechanism does not introduce 
prohibitive computational overhead.\\

\begin{table}[h!]
\centering
\small
\setlength{\tabcolsep}{8pt}
\renewcommand{\arraystretch}{1.25}
\caption{Model complexity and estimated 
inference time per WSI, measured on an 
NVIDIA GeForce RTX 3090.}
\label{tab:compute}
\begin{tabular}{lccc}
\hline
\textbf{Method} & \textbf{GFLOPs} & 
\textbf{Params (M)} & \textbf{Time (est.)} \\
\hline
PatchGCN & 30.5 & 1.19 & 0.12s \\
\textbf{Ours} & \textbf{353.9} & 
\textbf{21.67} & \textbf{\textasciitilde0.25s} \\
ProtoSurv & 627.3 & 39.1 & 0.29s \\
\hline
\end{tabular}
\end{table}



\section{PCRA Inter-Subtype Attention 
Analysis - All Cohorts}
Figure~\ref{fig:attention_all} presents inter-subtype attention analysis for all remaining TCGA cohorts. Directionally consistent risk-discriminative patterns are observed across cohorts, though effect magnitude varies. STAD shows the strongest differences after KIRC, with high-risk patients exhibiting concentrated attention toward $S_2$ and $S_3$, while low-risk patients show more distributed attention. LUSC and COAD show moderate but consistent differences, while PAAD and BRCA exhibit smaller effect magnitudes, consistent with the known prognostic complexity of these cancer types. Across all cohorts, attention sparsity in certain subtype pairs indicates that PCRA selectively weights survival-relevant inter-subtype interactions rather than attending uniformly.

\section{Qualitative Heatmap Interpretation with Domain Expert}
Interpretation of representative patches and heatmaps are provided by an expert with domain background in clinical translational research and molecular biology.


\textbf{PCRA Inter-Subtype Attention Interpretation (COAD)}

Referring to the attention scores in Figure 3 of the main paper, our domain specialist visually reviewed the top-attended patches for each $S_i$ and described the visual tissue architecture distinguishing each subtype, offering the following likely biological interpretation: "$S_3$ was consistently characterized as fibrous, desmoplastic stroma with spindle cells, while $S_4$/$S_5$ corresponded to glandular adenocarcinoma. The model routes glandular-tumour attention through fibrous stroma regardless of outcome. This is somewhat consistent with stroma being a prognostic factor in CRC. The model anchors on the stroma (S3) compartment, and that outcome-associated differences was not detectable. " Stroma content has repeatedly been shown to carry prognostic weight in colorectal cancer, with a meta-analysis of 7,934 patients across 21 studies finding that a high tumor-stroma ratio was significantly associated with worse overall, disease-free, cancer-specific, and recurrence-free survival~\cite{shang2025tumorstroma}.
Equivalent inter-subtype attention analyses and interpretation for the remaining five cohorts are provided in the Supplementary Material (Sec. 7), with directionally consistent risk-discriminative reorganization patterns observed across cohorts.

\textbf{PCRA Inter-Subtype Attention Interpretation (BRCA)}

The raw attention matrices show S5 (invasive carcinoma with tumour
nests and lumen stricture in desmoplastic stroma) as the dominant
attention target in both high- and low-risk patients, indicating a
stable hub role for this subtype across risk groups. The main
difference between groups is the strength of the S1$\rightarrow$S5
contribution (S1: dense acellular collagenous stroma), which is
notably stronger in low-risk than in high-risk patients. In
contrast, S2 (tumour cells) shows near-identical self-attention
across both groups (0.81 in each), indicating this subtype's
attention behavior is risk-invariant and isolated from the rest of
the matrix. A likely biological interpretation offered here is that "S5, as the
subtype most consistent with invasive carcinoma in desmoplastic
stroma, represents the diagnostic tissue that the model consistently
attends to." This is consistent with clinicopathological evidence that
desmoplastic stroma \cite{tan_neutrophils_2025} and elevated
tumor-stroma content is broadly associated with poorer-prognosis
breast cancer, particularly in triple-negative subtypes
\cite{vangangelt2017tsr}.

\textbf{PCRA Inter-Subtype Attention Interpretation (STAD)}

Beyond the overall shift in attention toward S2 (glandular
epithelium), the raw attention matrices reveal a broader
reorganization in \emph{how} subtypes interact between risk groups,
not just \emph{how much}. In low-risk patients, S2 receives
negligible attention from any subtype; interactions instead
concentrate around S4 (scattered large cells, possibly signet-ring
cells, or stroma with inflammatory cells) and, secondarily, S3
(moderately differentiated glandular adenocarcinoma), consistent
with tumour-centric, self-reinforcing behavior. In high-risk
patients, S2 becomes a convergence point, drawing input from
multiple source subtypes that shift from distributed to more
committed, single-target attention. This indicates the high-risk
pattern reflects a structural reorganization of the attention graph
rather than a uniform increase in attention magnitude.
A likely biological interpretation offered here is that "high-risk
STAD attention converges on mucinous, actively secreting, or poorly
cohesive glandular tumour (S2) rather than organized, intestinal-type
glandular architecture (S3, S5)".


Across cohorts, hub identity is risk-dependent in KIRC
and STAD but risk-invariant in COAD and BRCA, and self-attending
"island" subtypes that ignore the hub, as seen with S2 here, are
observed in BRCA.

\section{Kaplan-Meier Survival Curves - 
All Baselines}
\begin{figure}[h!]
\centering
\includegraphics[width=\columnwidth]{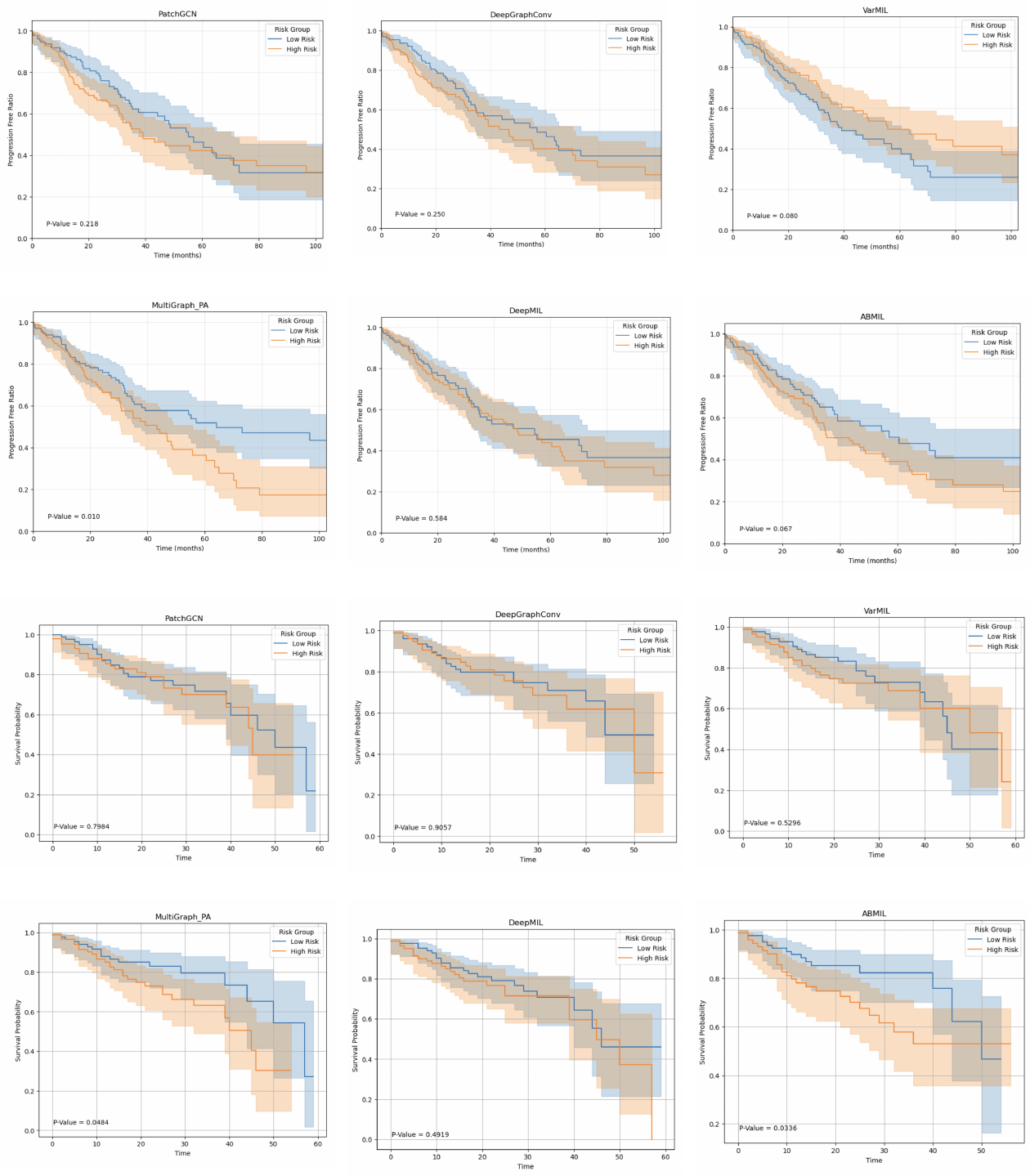}
    \vspace{-40pt}
\caption{Kaplan-Meier survival curves for 
all baseline methods on LUSC and COAD. 
Patients are stratified into high- and 
low-risk groups using the median predicted 
risk score from aggregated out-of-fold 
predictions. Shaded areas indicate 95\% 
confidence intervals. Log-rank p-values 
are reported per method and cohort.}
\label{fig:km_all}
\end{figure}

\begin{figure*}[h]
\centering
\includegraphics[width=\textwidth]{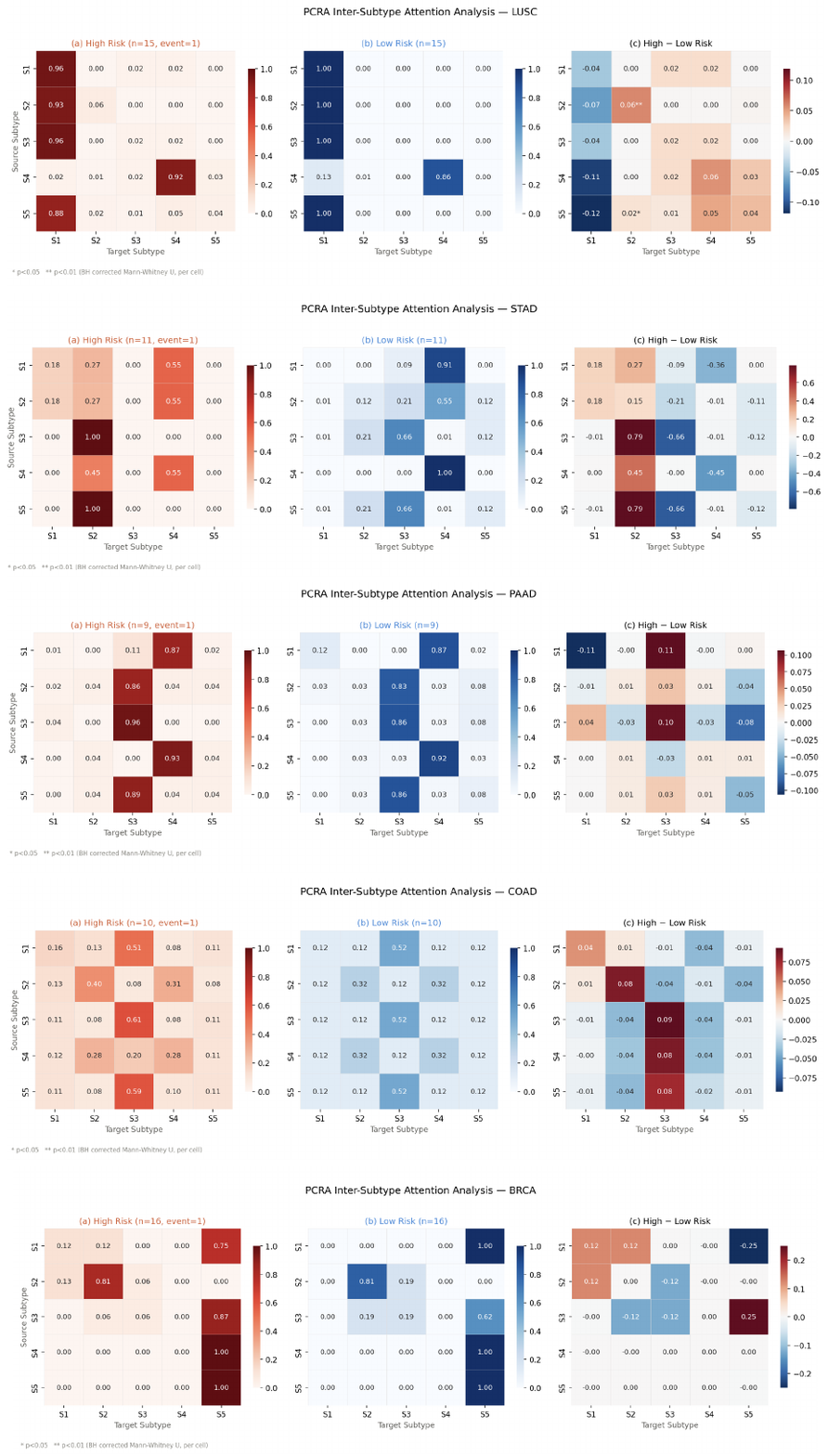}
\caption{PCRA inter-subtype attention analysis 
for all remaining TCGA cohorts (LUSC, STAD, 
PAAD, COAD, BRCA). For each cohort: (a) mean 
inter-subtype attention matrix for high-risk 
patients , (b) low-risk patients (median split of predicted risk), and (c) their 
difference (High $-$ Low Risk). Entry $(i,j)$ 
represents mean PCRA attention weight from 
morphological subtype $S_i$ to $S_j$. Groups 
are balanced by random subsampling (seed$=42$). 
$^*p{<}0.05$, $^{**}p{<}0.01$ (Mann-Whitney 
U, Benjamini-Hochberg corrected). Subtype 
indices are derived independently per cohort 
and fold and do not imply correspondence 
across datasets.}
\label{fig:attention_all}
\end{figure*}

Figure~\ref{fig:km_all} presents 
Kaplan-Meier survival curves for all 
baseline methods on LUSC and COAD, the 
two cohorts achieving statistically 
significant risk stratification with 
MultiGraph-PA. Across both cohorts, 
most baseline methods fail to achieve 
consistent risk group separation, with 
ProtoSurv and PANTHER showing no 
statistically significant stratification. 
ABMIL achieves significance on COAD 
but fails to generalize to LUSC, 
highlighting its limited cross-cohort 
robustness. These results suggest that explicitly modeling inter-subtype interactions via PCRA can yield more consistent and discriminative risk 
stratification than existing prototype-based 
and graph-based approaches.

High-/low-risk groups were defined via a median split on the model's
predicted risk score (Attn\_Net\_Gated output), and separation was assessed
with the log-rank test on the resulting Kaplan--Meier curves. MultiGraph-PA
is the only model achieving statistically significant risk stratification
on both LUSC ($p=0.0183$) and COAD ($p=0.0485$), with the largest hazard
ratio between predicted risk groups on LUSC (HR$=1.58$) among all
significant models.

\begin{table}[t]
\centering
\caption{Kaplan--Meier survival analysis (log-rank test between predicted
high-/low-risk groups) for LUSC and COAD. Bold denotes the best-performing
model per cohort; underline denotes a statistically significant log-rank
test ($p<0.05$).}
\label{tab:km_supp}
\setlength{\tabcolsep}{4pt}
\resizebox{\columnwidth}{!}{%
\begin{tabular}{lcc|cc}
\toprule
\multirow{2}{*}{\textbf{Model}} & \multicolumn{2}{c}{\textbf{LUSC}} & \multicolumn{2}{c}{\textbf{COAD}} \\
\cmidrule(lr){2-3} \cmidrule(lr){4-5}
 & Log-rank $p$ & HR & Log-rank $p$ & HR \\
\midrule
DeepMIL        & 0.584 & 1.111 & 0.492 & 1.227 \\
ABMIL          & 0.067 & 1.427 & \underline{0.034} & 1.980 \\
VarMIL         & 0.081 & 0.714 & 0.530 & 1.207 \\
PatchGCN       & 0.218 & 1.267 & 0.798 & 1.080 \\
DeepGraphConv  & 0.251 & 1.246 & 0.906 & 1.033 \\
PANTHER        & 0.101 & 1.370 & 0.289 & 0.711 \\
ProtoSurv      & 0.748 & 1.063 & 0.349 & 0.740 \\
MultiGraph-PA  & \underline{\textbf{0.018}} & \textbf{1.576} & \underline{\textbf{0.049}} & \textbf{1.822} \\
\bottomrule
\end{tabular}}
\end{table}



\begin{table}[h]
\centering
\caption{Log-rank test results for risk group stratification across all six cohorts for MultiGraph\_PA. Patients are stratified into high- and low-risk groups using the median predicted risk score from aggregated out-of-fold predictions. Bold indicates $p<0.05$.
\vspace{10pt}}
\label{tab:km_supp}
\begin{tabular}{lcc}
\toprule
\textbf{Cohort} & Log-rank $p$ & HR \\
\midrule
KIRC  & \textbf{0.0462} & \textbf{2.337} \\
LUSC  & \textbf{0.0183} & \textbf{1.5763} \\
PAAD  & 0.2377 & 1.124 \\
STAD  & 0.188 & 1.4231 \\
BRCA  & 0.1423 & 2.1741 \\
COAD  & \textbf{0.0485} & \textbf{1.8224} \\
\bottomrule
\end{tabular}
\end{table}

\section{Paired Statistical Comparison}

Table \ref{tab:stat} reports paired statistical comparisons against
the strongest baseline per cohort; MultiGraph-PA achieves
statistically significant improvement in BRCA and PAAD (both
$t$-test and Wilcoxon $p<0.05$), with directionally positive but
non-significant differences in the remaining four cohorts.

\begin{table}[t]
\centering
\caption{Paired statistical comparison between MultiGraph-PA and the 
strongest baseline per cohort (5-fold $\times$ 5-seed, $n{=}25$ for 
all cohorts). An asterisk ($^{*}$) marks
$p<0.05$ for that test. PAAD and BRCA are significant under both tests;
KIRC, STAD, and COAD are not significant under either; LUSC is significant
under the paired $t$-test ($p=0.049$) but not under Wilcoxon signed-rank
($p=0.101$).}
\label{tab:stat}
\setlength{\tabcolsep}{3pt}
\resizebox{\columnwidth}{!}{%
\begin{tabular}{lcccccc}
\toprule
Cohort & Ours & Base. & Diff & Wilc. $p$ & $t$ $p$ & 95\% CI \\
\midrule
KIRC & 0.712 & 0.690 & +0.022 & 0.313 & 0.291 & [$-$0.009, 0.053] \\
LUSC & 0.609 & 0.588 & +0.021 & 0.101 & 0.049$^{*}$ & [0.002, 0.041] \\
PAAD & 0.626 & 0.587 & +0.038 & 0.028$^{*}$ & 0.018$^{*}$ & [0.010, 0.069] \\
STAD & 0.612 & 0.582 & +0.030 & 0.438 & 0.371 & [$-$0.022, 0.082] \\
BRCA & 0.659 & 0.616 & +0.044 & 0.037$^{*}$ & 0.021$^{*}$ & [0.011, 0.078] \\
COAD & 0.660 & 0.655 & +0.005 & 0.729 & 0.808 & [$-$0.035, 0.046] \\
\bottomrule
\end{tabular}}
\end{table}

\section{k-sensitivity ablation}

\textbf{Why $k<3$ was not explored}
Values below $k{=}3$ risk collapsing distinct morphological patterns into a single overly broad subtype, undermining the core premise of PCRA, since modeling inter-subtype \emph{interactions} requires a sufficient number of distinct subtypes to interact in the first place. This constraint is also architectural: the inter-subtype attention matrix scales as $K{\times}K$, so very small $k$ (e.g., $k{=}2$) yields a matrix too sparse to support the interpretable, statistically testable interaction patterns central to our analysis in Section~4.5. We therefore treat $k \geq 3$ as the practical lower bound for a meaningful hierarchical decomposition. We note that the central contribution of this work is PCRA and the
hierarchical subtype-aware architecture, not an exhaustive
$k$-sensitivity study. $k{=}5$ was fixed \emph{a prior} following
established practice~\cite{yao2020deepattnmisl}, and the $k \in \{3,7,9\}$
sweep is intended to demonstrate reasonable robustness around this
choice rather than to optimize $k$ per cohort. Cohort-specific $k$
selection remains a natural direction for future work.
\begin{table}[h!]
\centering
\caption{Effect of $k{=}3$ vs.\ $k{=}5$ (four cohorts).
C-index (mean$\pm$std). \underline{Underline}: best result.}
\label{tab:k3_vs_k5}
\footnotesize
\begin{tabular}{lcc}
\toprule
\textbf{Dataset} & $k{=}3$ & $k{=}5$ \\
\midrule
KIRC & \underline{0.72{\scriptsize$\pm$0.01}} & 0.71{\scriptsize$\pm$0.03} \\
LUSC & 0.58{\scriptsize$\pm$0.01} & \underline{0.60{\scriptsize$\pm$0.02}} \\
PAAD & 0.61{\scriptsize$\pm$0.01} & \underline{0.62{\scriptsize$\pm$0.02}} \\
STAD & \underline{0.61{\scriptsize$\pm$0.03}} & \underline{0.61{\scriptsize$\pm$0.04}} \\
\bottomrule
\end{tabular}
\end{table}


\begin{table}[h!]
\centering
\caption{Effect of number of morphological 
subtypes $k \geq 5$. C-index (mean$\pm$std). 
\underline{Underline}: best result.}
\label{tab:gnn_variants_part2}
\footnotesize
\begin{tabular}{lccc}
\toprule
\textbf{Dataset} & $k{=}5$ & $k{=}7$ & $k{=}9$ \\
\midrule
KIRC & \underline{0.71{\scriptsize$\pm$0.03}} & 0.66{\scriptsize$\pm$0.04} & 0.70{\scriptsize$\pm$0.02} \\
LUSC & \underline{0.60{\scriptsize$\pm$0.02}} & 0.58{\scriptsize$\pm$0.05} & 0.59{\scriptsize$\pm$0.01} \\
PAAD & 0.62{\scriptsize$\pm$0.02} & 0.58{\scriptsize$\pm$0.01} & \underline{0.63{\scriptsize$\pm$0.03}} \\
STAD & \underline{0.61{\scriptsize$\pm$0.04}} & 0.60{\scriptsize$\pm$0.01} & 0.57{\scriptsize$\pm$0.03} \\
BRCA & \underline{0.66{\scriptsize$\pm$0.03}} & 0.63{\scriptsize$\pm$0.04} & 0.54{\scriptsize$\pm$0.02} \\
COAD & \underline{0.66{\scriptsize$\pm$0.03}} & 0.63{\scriptsize$\pm$0.07} & 0.59{\scriptsize$\pm$0.05} \\
\bottomrule
\end{tabular}
\end{table}

k=5 yields the best or near-best C-index in five of six cohorts,
with performance generally declining at higher k except for PAAD,
which peaks at k=9.

\section{Extension to an Additional Cohort: Prostate Cancer TMA (VPC)}
\label{sec:external_validation}
To assess whether MultiGraph-PA extends to a different cancer type
and tissue format, we evaluate it on the VPC (Vancouver Prostate
Cancer) tissue microarray (TMA) cohort,
from 487 patients, following the same patient-stratified
5-fold cross-validation protocol used for the six TCGA cohorts
(Sec.3 main paper). Unlike TCGA, which consists of
whole-slide images, VPC is a TMA-based cohort, with each core
processed using the same pipeline described in
main paper (UNI embeddings, K-means subtype
assignment, and identical graph construction).

\begin{figure}[H]
\centering
\includegraphics[width=0.35\linewidth]{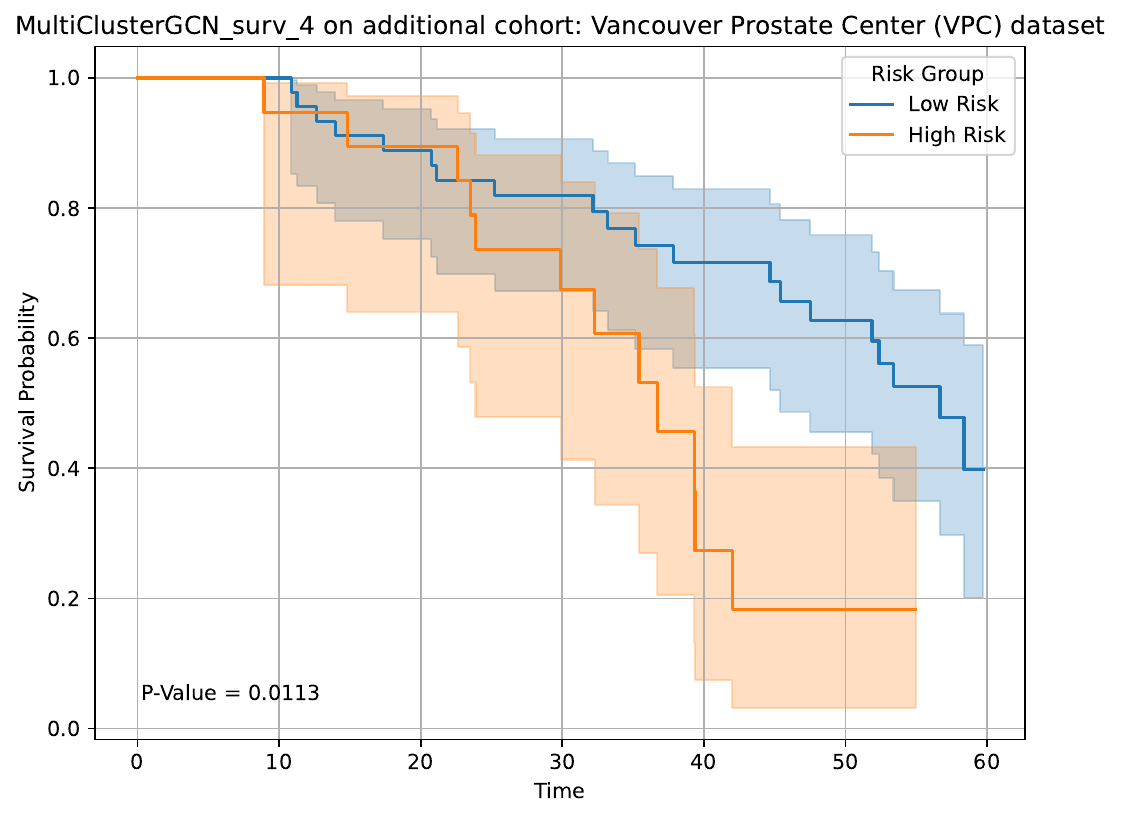}
\caption{Kaplan-Meier survival curves on the VPC cohort, comparing
high- and low-risk groups stratified by MultiGraph-PA's median
predicted risk score. Shaded areas indicate 95\% confidence
intervals; log-rank $p$-value is annotated within the panel.}
\label{fig:km_vpc}
\end{figure}

MultiGraph-PA achieves a C-index of $0.640\pm0.018$ on the VPC
cohort (mean$\pm$std across 5 folds: 0.638, 0.668, 0.629, 0.649,
0.617), comparable to its overall performance on the TCGA cohorts(unweighted mean C-index 0.64), indicating that the model's morphological subtype structure and
PCRA attention mechanism apply effectively beyond whole-slide
imaging to a TMA-based cohort of a different cancer type. This
exceeds two representative graph-based baselines evaluated on the
same cohort under identical conditions: PatchGCN ($0.555\pm0.018$)
and DeepGraphConv ($0.537\pm0.040$). Risk group stratification
remains statistically significant (log-rank $p=0.0113$, HR$=2.60$),
consistent with the risk separation observed on TCGA. Training a single model across all seven cohorts and validating on a fully held-out external dataset is a
natural direction for future work.

\section{Morphological Subtype Patch Visualizations}

\begin{figure*}[h]
\centering
\includegraphics[width=\textwidth]{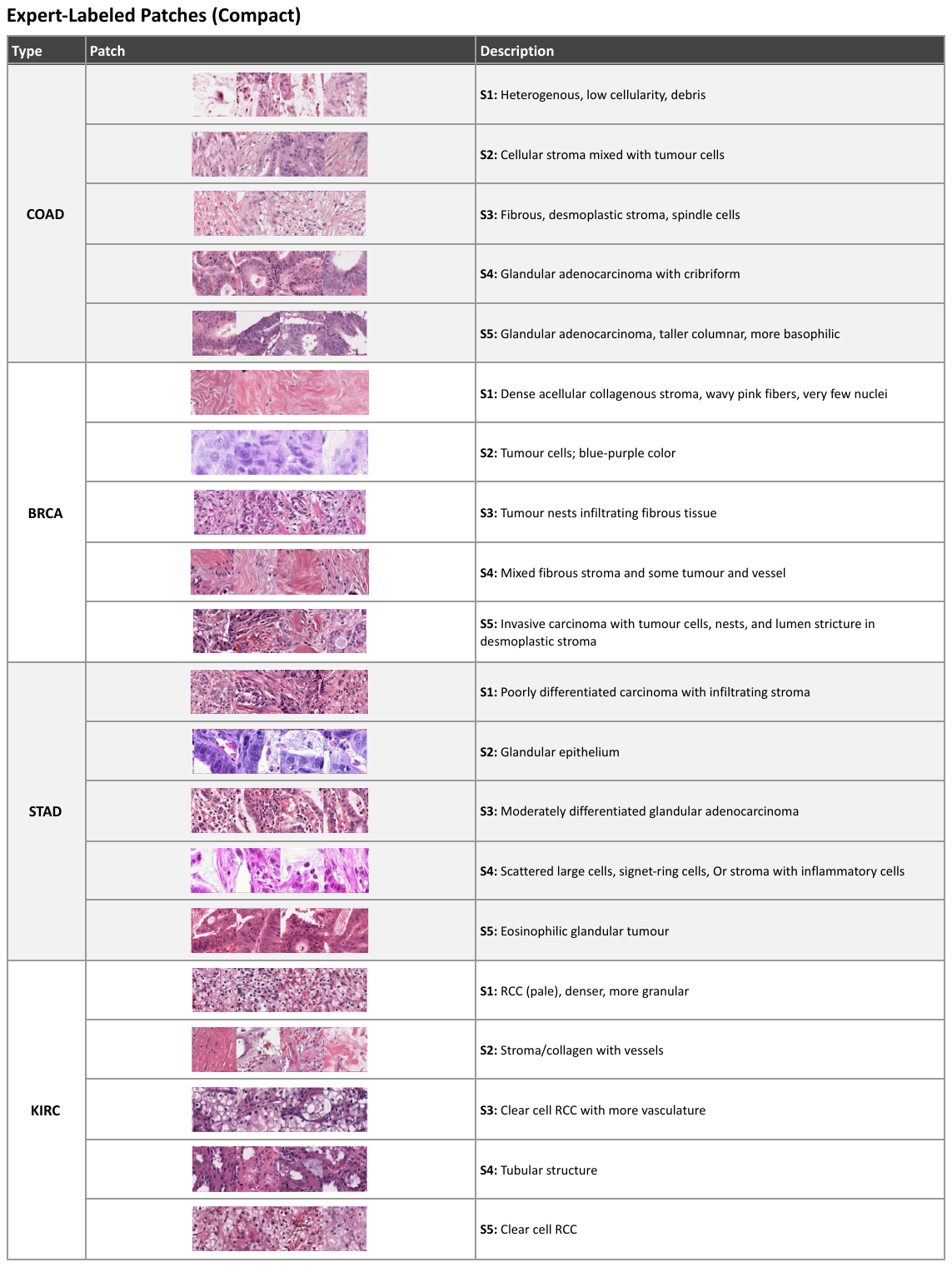}
\caption{Representative patches per morphological subtype for KIRC, BRCA, STAD and COAD (one representative fold), selected by cosine similarity to the subtype centroid. A domain specialist reviewed the patches qualitatively to aid interpretation of the inter-subtype attention heatmaps in Fig.~3; descriptions reflect visual tissue architecture only, not diagnostic tissue categories. Patches within a row look consistent in UNI embedding space, rows are visually distinct within each cohort, and the reviewer could describe each subtype in distinct tissue-level terms. This qualitatively supports that clustering yields coherent, separable subtypes rather than an embedding artifact. Subtype indices are assigned independently per cohort and fold and imply no cross-cohort correspondence or biological ground truth.}
\label{fig:patch_review_all}
\end{figure*}

Representative patches per subtype are shown in
Fig.~\ref{fig:patch_review_all}. The inter-subtype attention patterns
(Fig.~3, main paper) were qualitatively reviewed by a specialist
with domain background in clinical translational research and
molecular biology. Referring to the attention scores in Figure~3,
the reviewer examined the top-attended patches for each $S_i$ and
described the visual tissue architecture distinguishing each
subtype. The primary purpose of this review is to aid interpretation
of the attention heatmaps in Fig.~3, i.e., to give readers a
concrete visual sense of what each $S_i$ looks like when
interpreting which subtypes receive elevated attention in high- vs.
low-risk patients. As a secondary observation, the fact that the
reviewer could consistently describe each subtype using distinct
tissue-level language also serves as an independent, qualitative
confirmation that the unsupervised clusters are morphologically
separable, rather than an artifact of the embedding space. Consistent
with Sec.~3.1 of the main paper, these descriptions are offered to
support interpretability and morphological distinctness, and do not
constitute a formal diagnostic or tissue-type classification. 

\vspace{10pt}



\end{document}